\documentclass{article}

\usepackage{graphicx} 
\usepackage{hyperref}       
\usepackage{url}            
\usepackage{amsmath}
\usepackage{booktabs}
\usepackage{graphicx}
\usepackage{float}
\usepackage{array}

\usepackage[a4paper, margin=2.75cm]{geometry}

\title{Prediction of SLA Violation and Resolution Time in ITSM: Multi-Task Learning and Time Binning}

\author{%
  \href{https://www.linkedin.com/in/elhadri-ranya/}{\includegraphics[scale=0.06]{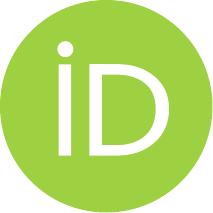}\hspace{1mm}Ranya  EL HADRI}\thanks{Data scientist at Easyvista} \\
  Global AI Lab - EasyVista\\
  \texttt{relhadri@easyvista.com}
  \and
  \href{https://www.linkedin.com/in/daniel-beqaj-3254729a/}
  {\includegraphics[scale=0.06]{orcid.pdf}\hspace{1mm}Daniel BEQAJ}\thanks{Intern data scientist at EasyVista} \\
  Global AI Lab - EasyVista\\
  \texttt{dbeqaj@easyvista.com}
  \and
  \href{https://www.linkedin.com/in/ali-ait-bachir-01070b10/}
  {\includegraphics[scale=0.06]{orcid.pdf}\hspace{1mm}Ali AIT-BACHIR}\thanks{Global AI manager at EasyVista} \\
  Global AI Lab - EasyVista\\
  \texttt{aait-bachir@easyvista.com}
}

\date{Decembre 2026}

\begin{document}

\maketitle

\begin{abstract}
ITSM tickets contain heterogeneous information combining textual, categorical, and numerical data. In this study, we investigate the use of real data to predict SLA violations and ticket resolution time of tickets. We adapt the MMoTE multi-task model to our use case and combine it with Dual Embedding Architecture, then we study the impact of time binning to time predection. Finally we evaluate the proposed approach on two real-world datasets from our ITSM platform. Results show that the model achieves Weighted F1 scores of 0.77 and 0.78 for SLA violation prediction. While exact resolution-time regression remains difficult, reformulating resolution time as a three-class classification problem provides more stable results, achieving Weighted F1 scores of 0.73 and 0.70 in the final architecture comparison. Overall, the results demonstrate the potential of combining semantic and structured features with operationally relevant prediction objectives for ITSM ticket prediction.
\end{abstract}

\section{Introduction}

IT Service Management (ITSM) is the process of managing IT services to ensure they function correctly and meet user requirements. ITSM tickets are used to report incidents, such as technical problems or service interruptions, and to submit service requests, such as access provisioning, software installation, or general IT assistance. Managing these tickets efficiently  involves predicting resolution times and ensuring that they will meet the Service Level Agreement (SLA) deadlines, which helps IT teams prioritize urgent issues, prevent delays, and allocate resources more effectively \cite{zuev2018machine}.

However, predicting SLA violations and resolution times from ITSM tickets is challenging because they contain diverse data types, their text descriptions can involve complex meanings, and resolution times can vary significantly from one ticket to another. These challenges lead to two main research questions: Can multi-task learning effectively integrate diverse types of ITSM ticket data to predict both SLA violations and resolution times? And can dividing resolution times into specific operational intervals provide better predictions for resolution time?

In this article, we want to address these research questions through two main methodological contributions, complemented by an empirical evaluation. First, we adapt the MMoTE model \cite{wang2024multitask} for heterogeneous ITSM tickets by combining textual descriptions, represented using Dual Embeddings \cite{kataria2025dual}, with categorical and numerical features to jointly predict SLA violations and resolution times. Second, we compare two approaches for resolution time prediction: direct regression and classification into three operationally relevant intervals: less than 8 hours, between 8 and 24 hours, and 24 hours or more. Finally, we conduct an empirical evaluation of the proposed model and prediction approaches on two real-world ITSM datasets, to compare performance, identify limitations, and evaluate the advantages of combining diverse ticket information with multi-task prediction.

The remainder of this article is structured as follows. The next sections present related work, the datasets and problem formulation, and the proposed methodology. The experiments and results are then presented and discussed, before concluding with future research directions.

\section{Related work}

In the literature, several studies focus on prediction in the field of ITSM. However, we have concentrated on those that directly address the two issues of interest to us: estimating resolution time and predicting SLA. Among the early studies, Zuev et al. \cite{zuev2018machine} use historical information on tickets, specialists, and temporal data to predict resolution time. In particular, they highlight the importance of variable engineering, as well as the imbalance between tickets that meet or not their SLAs. Other studies, such as those by Haw et al. \cite{haw2022improving} and Caturkusuma et al. \cite{caturkusuma2025predicting}, also address resolution time prediction using regression models. For their part, Swain et al. \cite{swain2023key} directly examine the factors that influence SLA compliance. Overall, this research shows that the information available in ITSM systems can be used to anticipate ticket behavior and facilitate ticket management. However, the two prediction objectives are, at this stage, studied separately.

Beyond these studies, the field of Predictive Process Monitoring (PPM) offers interesting approaches for anticipating the evolution and remaining duration of a process based on information available during its execution. For example, Tax et al. \cite{tax2017predictive} use LSTM networks to predict the next event in a process as well as its occurrence date, which makes it possible, in particular, to estimate the process’s subsequent steps and its remaining duration. This approach illustrates the possibility of sharing a single architecture across multiple prediction objectives. In the same perspective, Wang et al. \cite{wang2024multitask} propose MMoTE, a multi-task learning architecture based on multiple expert networks and task-specific selection mechanisms. It allows representations to be shared across multiple prediction objectives while maintaining a certain degree of focus for each. This work is particularly relevant to our case, since predicting SLA violations and resolution time are two related tasks. However, MMoTE was initially designed to process event sequences from process logs (event logs). In our case, the observations are not event sequences, but tickets represented by textual, categorical, and numerical data. 

Another important aspect in our case concerns the processing of textual descriptions in support tickets, as they represent a significant source of useful information for prediction. However, the use of this information requires an appropriate representation, particularly when the texts contain domain-specific terms or are written in different languages. In this regard, Kataria et al. \cite{kataria2025dual} propose an architecture based on Dual Embeddings for the multilabel classification of support tickets. Their solution combines two semantic representations of the text: one to provide general knowledge, and a second to better account for domain-specific details. These two representations are then fused using an attention mechanism. Although this approach was initially developed for ticket filtering rather than for predicting SLA violations or resolution times, it represents an interesting direction for better extracting textual information from our tickets.

Several studies, such as those by Haw et al. \cite{haw2022improving} and Caturkusuma et al. \cite{caturkusuma2025predicting}, approach the prediction of resolution time as a regression problem, where the goal is to directly estimate a duration as a numerical value. However, since predicting an exact value remains difficult and limited, another approach consists of transforming the duration into categories corresponding to predefined intervals. From this perspective, Shah et al. \cite{shah2022label} explore a reformulation of regression as classification through their Binary-Encoded Labels method, which represents a continuous target using multiple classification outputs. The authors show that this reformulation can improve performance in certain prediction contexts. Although this method does not directly divide a duration into intervals, it provides further motivation to explore a classification-based formulation of an initially continuous target. In our case, this approach also allows us to consider predicting resolution time in the form of categories that are more easily exploitable from an operational perspective.

Overall, the studies reviewed provide complementary insights but do not present an approach that directly integrates the various dimensions of our problem. Studies in ITSM demonstrate the value of historical data and ticket characteristics for prediction. PPM offers models capable of addressing multiple objectives jointly, while approaches based on Dual Embeddings enhance textual representations. Finally, reformulating regression as a classification problem opens up another possibility for predicting resolution time. Our work combines these different approaches by adapting the MMoTE architecture to represent ITSM tickets, combining textual, categorical, and numerical information to jointly predict SLA violations and resolution time. It also integrates a classification-based formulation of resolution time, divided into three operational intervals. The various steps of this approach are presented in the following sections.

\section{Data and problem formulation}

\subsection{Datasets and input features}

In this work, we use real-world datasets of two organizations, collected from our ITSM platforms and referred to as Company1 and Company2. The datasets contain 64,175 and 112,798 tickets, respectively, covering a period of two years, where each ticket is described by 27 raw variables.

Even though the datasets share a common schema and came from the same platform, they represent different organizational environments, as they come  from different countries and are written in different languages, reflecting differences in textual content and operational practices.

To treat and preprocess the imput features, both datasets go through a common preparation pipeline to remove redundant and uninformative variables, as well as observations that do not meet the data quality requirements. As the input features are of different types, they are grouped into three categories to ensure appropriate treatment: textual, categorical, and numerical or temporal variables.

Starting with the textual features, that are represented by the title and description fields. These fields are provided by the ticket creator and are intended to describe the reported issue or provide contextual information about the ticket. However, they may contain noise, such as HTML tags, images, and other non-informative elements, which are removed during the initial preprocessing stage.

Next, we consider categorical features, which describe different attributes of the ticket, such as urgency, impact, request origin, department, and location. Some of these variables, particularly those identifying users or employees, have high cardinality. Others, such as the ticket catalog path, follow a hierarchical structure (e.g., incidents/platform). These different characteristics require specific preprocessing strategies, especially for handling missing values and encoding categories. Therefore, categorical features are treated separately, with the encoding method depending on the requirements of each model.

Finally, numerical variables include SLA-related indicators and other quantitative information. Temporal features are derived from ticket submission timestamps and include the year, month, day, hour, and day of the week. We also consider additional numerical variables, such as the number of open tickets at the time a new ticket arrives and the number of public holidays in the corresponding month. Missing numerical values are handled using median imputation, while predefined thresholds are applied to limit the influence of extreme values.

To conclude, as SLA and resolution time predictions may be performed at early stages of the ticket lifecycle, an important consideration is the availability of each feature at prediction time. For instance, if the prediction is made when a ticket is created, the input features must be computed using only information available at submission time. In particular, variables based on subsequent ticket actions, status changes, or the last employee who handled the ticket may introduce data leakage. Their use must therefore be restricted to information available at the prediction time. This is an important consideration throughout the dataset preparation process.

\subsection{Prediction targets and their characteristics}

Based on our two main prediction objectives, we consider three supervised prediction tasks: binary SLA violation classification, continuous resolution-time regression, and resolution-time classification into predefined operational intervals.

Let $t_{\mathrm{sub}}$ be the ticket submission timestamp (in seconds), $t_{\mathrm{end}}$ its resolution timestamp (in seconds), and $t_{\mathrm{SLA}}$ the applicable resolution deadline.

\paragraph{SLA violation classification.}
The binary target is defined as
\begin{equation}
y_{\mathrm{SLA}} =
\begin{cases}
1, & \text{if } t_{\mathrm{end}} > t_{\mathrm{SLA}},\\
0, & \text{otherwise}.
\end{cases}
\label{eq:sla_target}
\end{equation}
A ticket is labeled as an SLA violation if it is resolved after its deadline; otherwise, it is assigned to the non-violation class.

\paragraph{Resolution-time prediction.}
Resolution time is defined as the elapsed time between submission and resolution, expressed in hours:
\begin{equation}
y_{\mathrm{time}} =
\frac{t_{\mathrm{end}} - t_{\mathrm{sub}}}{3600},
\label{eq:resolution_time}
\end{equation}
where timestamps are expressed in seconds. We consider two formulations of this target:
\begin{itemize}
    \item \textbf{Regression:} predict the continuous resolution time in hours.
    \item \textbf{Three-class classification:} assign each ticket to one of three duration intervals:
\end{itemize}
\begin{equation}
y_{\mathrm{time}}^{\mathrm{class}} =
\begin{cases}
0, & 0 \leq y_{\mathrm{time}} < 8,\\
1, & 8 \leq y_{\mathrm{time}} < 24,\\
2, & y_{\mathrm{time}} \geq 24.
\end{cases}
\label{eq:resolution_time_classes}
\end{equation}

These classes represent tickets resolved within 8 hours, between 8 and 24 hours, and after at least 24 hours, respectively.

As with the inputs, the targets also present some challenges to consider for prediction. A primary challenge comes from the imbalance in the SLA class. In both datasets, tickets that do not meet the SLA for 25\% of the total, while the remaining 75\% are resolved before the defined deadline. Therefore, this imbalance makes overall accuracy alone insufficient to assess classification performance: A classifier that primarily predicts the majority class may achieve good accuracy but may also fall in terms of precision, recall, and F1 score when measured by overall discrimination.

Another challenge relates to targets and the asymmetric distribution of resolution times. This variable represents a highly right-skewed distribution: many tickets are resolved relatively quickly, while a small number of them require longer resolution times. For the raw target related to resolution time, the observed asymmetry is 7.216. This kind of distribution, for regression tasks, is problematic, because for many regression models, including neural networks, such strong skewness can make model training more difficult and cause large target values to dominate the loss. To solve this problem, we used \textit{log1p} transformation\footnote{
\(\operatorname{log1p}(x)=\ln(1+x)\), for \(x>-1\).
} on the raw data and created this new feature that could be used instead of the raw values. Then, at inference time, we can always use the inverse function after the result of the model.

\begin{figure}[h]
    \centering
    \includegraphics[width=1\textwidth]{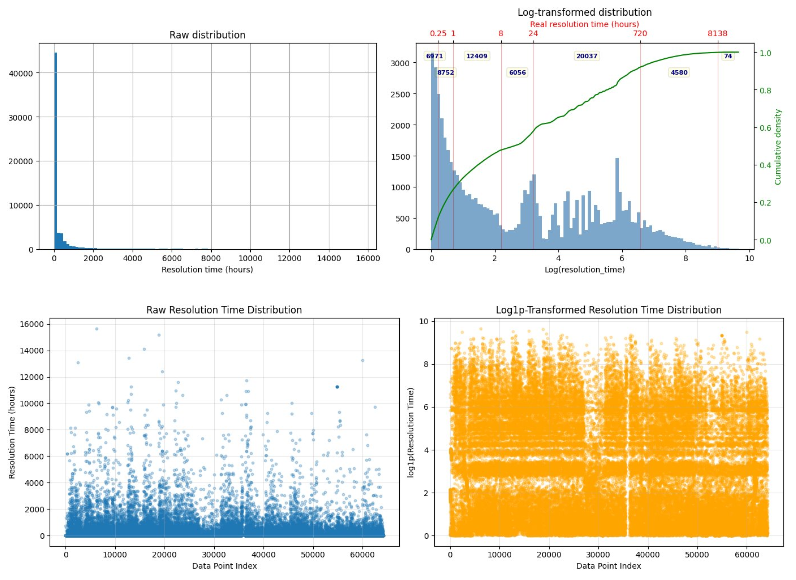}
    \caption{Resolution\_time log1p transformation (Company1)}
    \label{fig:resolution-time-log1p-transformation}
    \end{figure}

As shown on scatter plots on figure~\ref{fig:resolution-time-log1p-transformation}, \textit{log1p} effectively disperses the
data more symmetrically compared to the original distribution. This change can also be
confirmed numerically by the significant decrease of the skewness from 7.216 to 0.448 after the transformation, indicating a much more symmetric distribution with only a slight positive skew. 

In conclusion, the binary classification directly addresses SLA compliance, regression estimates the expected resolution time, while the three-class classification provides a more approximate representation of resolution time. This can be useful when distinguishing between operationally relevant time ranges is more important than predicting an exact number of hours, as in our business context.

These characteristics motivate the use of a multi-task learning framework capable of exploiting heterogeneous ticket information while handling both continuous and categorical formulations of resolution time. The following section presents the methodology used and the proposed architecture.

\section{Methodology}

\subsection{Adaptation of MMoTE to ITSM tickets}

MMoTE is relevant to our problem due to its multi-task prediction mechanism. However, its original architecture is not directly suited to the nature of our data, because it was initially designed to process event sequences (event logs).

As input, the model takes event sequences from a process’s logs. In our case, each observation corresponds to an individual ticket, which contains textual, categorical, and numerical information, as described earlier. It is therefore necessary to adapt the representation of the inputs before using MMoTE’s hierarchical multitasking mechanism. The steps of this adaptation are as follows:

\begin{itemize}
    \item \textbf{Ticket feature tokenization:} In this first step, each variable is transformed into a representation with a common dimension. Textual variables are initially represented using TF-IDF; categorical variables undergo variable-specific embeddings; and numerical variables are projected using small MLP networks. At the end of this step, each variable contributes to the creation of a feature token.
    \item \textbf{Shared representation:} In this step, the tokens are concatenated and then fed into a Transformer encoder. They are then aggregated using a Global Average Pooling mechanism. The standardized numerical vector is also concatenated with this representation to construct the shared representation.
    \item \textbf{Multi-Gate Mixture of Experts:} The shared representation is then passed to the various experts. Each task has its own gating mechanism, which selects a weighted combination of experts. The experimental configuration used relies on eight experts.
\end{itemize}

Although this adaptation allows MMoTE to handle heterogeneous ticket features and learn a representation suited for multitask prediction, the TF-IDF-based textual representation remains limited in its ability to capture semantic information. This limitation is particularly significant in our case, since textual data constitutes the majority of our dataset, notably through ticket descriptions, which are multilingual.

\subsection{Integration of dual embeddings into MMoTE}

As mentioned earlier, titles and descriptions of ITSM tickets are multilingual and contain vocabulary specific to the ITSM domain, which can also vary from one client to another. So, to better leverage textual information, we therefore propose replacing the TF-IDF representation with an approach based on Dual Embedding, while retaining the rest of the MMoTE architecture.

The Dual Embedding approach relies on the use of two complementary language models to obtain richer textual representations. The first model, BERT\cite{devlin2019bert}, extracts a general semantic representation of the text, while the second model, Ollama\cite{wang2024multilingual}, provides a complementary semantic representation. The combination of these two representations is thus intended to better capture the various dimensions of the information contained in ticket descriptions.

The pipeline for integrating Dual Embedding into MMoTE consists of several steps:

\begin{enumerate}
    \item Extraction of text embeddings from the two language models, BERT and Ollama.
    \item Projection of the two representations into a shared 512-dimensional space.
    \item Fusion of the representations using an 8-head Cross-Attention mechanism.
    \item Projection of the fused representation onto a 128-dimensional vector.
    \item Integration of the resulting vector as a feature token into the MMoTE architecture, replacing the initial TF-IDF-based text representation.
\end{enumerate}

Both language models remain frozen during this approach. The embeddings are therefore pre-computed and cached so they can be reused during the various training and evaluation phases.

The rest of the MMoTE architecture is preserved, including the Transformer responsible for constructing the shared representation, the Mixture of Experts mechanism, and the task-specific prediction branches. So, the proposed modification focuses only on improving the textual representation, while keeping the multi-task learning capabilities of the original architecture.

\subsection{Multi-Task prediction and optimization}

Following the adaptation of the MMoTE architecture and the integration of the Dual Embedding mechanism, we now turn our attention to defining and optimizing prediction tasks. The proposed approach is initially based on two main business objectives: predicting SLA compliance and estimating ticket resolution time.

However, during the various experiments and model adjustments, we found that accurately predicting resolution time remained a particularly difficult task. Indeed, as noted earlier, this variable has a highly asymmetric distribution, and long resolution times can lead to significant prediction errors. To address this challenge, we introduced a third prediction task, which involves transforming the resolution time estimate into a classification problem. This approach allows us to predict resolution time categories rather than an exact value, which can provide a more robust prediction that is easier to use from an operational vision.

\begin{figure}[h]
    \centering
    \includegraphics[width=1\textwidth]{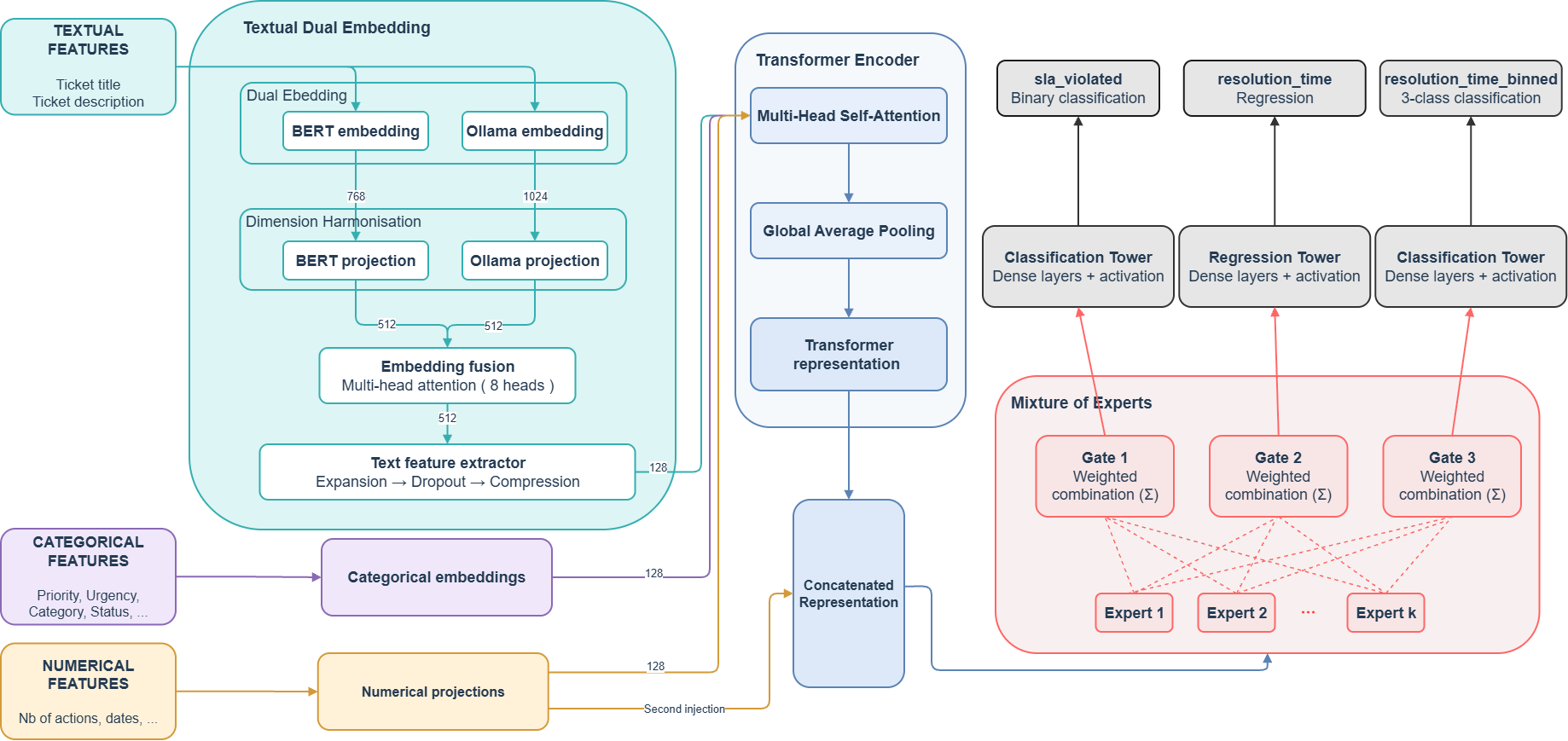}
    \caption{Proposed Approach}
    \label{fig:approach}
    \end{figure}

As a result, the proposed architecture simultaneously learns three complementary prediction tasks, as illustrated in Figure \ref{fig:approach}.

The model has three outputs:
\begin{itemize}
    \item SLA: a binary classification task that predicts whether a ticket’s SLA is met or violated.
    \item Resolution Time: a regression task that predicts a continuous value corresponding to the ticket’s resolution time. The target variable undergoes a logarithmic transformation using \textit{log1p} to account for its asymmetric distribution.
    \item Resolution Time Classification: a classification task that categorizes tickets into three groups based on their resolution time: $[0, 8)$, $[8, 24)$, and $[24, +\infty)$.
    It is important to note that this third task does not replace the resolution time regression but complements it by offering an alternative formulation of the same prediction objective. The choice of these three intervals was made following several experiments and discussions with the product teams to identify intervals that are relevant from an operational vision.
\end{itemize}

To train these three tasks simultaneously, we use a total loss function that combines the task-specific loss functions, weighted by specific coefficients:

\[
\mathcal{L}_{\text{total}}
=
\lambda_{\text{SLA}} \mathcal{L}_{\text{BCE}}
+
\lambda_{\text{reg}} \mathcal{L}_{\text{LogCosh}}
+
\lambda_{\text{cls}} \mathcal{L}_{\text{CE}}
\]

where the coefficients \(\lambda_{\text{SLA}}\), \(\lambda_{\text{reg}}\), and \(\lambda_{\text{cls}}\) represent the weights assigned to the three tasks, respectively.

The loss functions and target variables associated with each task are summarized in the following table:

\begin{table}[htbp]
    \centering
    \caption{Loss functions and target variables associated with each task}
    \label{tab:loss_functions}
    \begin{tabular}{lll}
        \hline
        \textbf{Task} & \textbf{Loss Function} & \textbf{Target Variable} \\
        \hline
        SLA Prediction & Binary Cross-Entropy & SLA Violated \\
        Resolution Time Regression & Log-Cosh Loss \cite{saleh2022statistical} & Resolution Time ($\log(1+x)$) \\
        Resolution Time Classification & Cross-Entropy & Resolution Time Bins \\
        \hline
    \end{tabular}
\end{table}

Regarding task weighting, an initial configuration was established by assigning equal weights to the three loss functions. Several experiments were then conducted to adjust these coefficients and improve the model’s overall performance. The results of those various configurations are presented in the following sections.

\section{Experiments and results}

\subsection{Setup, evaluation, and hyperparameter tuning}

To ensure a fair comparison between the baseline (the adapted MMoTE) and the proposed approach, each dataset is divided into training (70\%), validation (10\%), and test (20\%) sets, using a stratified split based on SLA Violated. The same split is maintained for all runs. Each model is trained ten times with different random seeds, and the results are presented as Mean ± Standard Deviation. Training of the multi-task models is limited to 35 epochs, with Early Stopping triggered after 10 epochs without improvement.

For evaluation, classification tasks are measured using Accuracy, F1 Macro\cite{sokolova2009systematic}, and F1 Weighted\cite{sokolova2009systematic}, while regression is evaluated using Mean Absolute Error (MAE)\cite{willmott2005advantages} and Mean Absolute Percentage Error (MAPE)\cite{hyndman2006another}. Given the class imbalance, Weighted F1 is preferred for analyzing classification performance. For regression, MAPE is used as the primary metric, since MAE is particularly sensitive to large errors associated with tickets that take a long time to resolve.

Hyperparameter optimization for MMoTE involved two aspects: task-specific loss weighting and architectural hyperparameter tuning. Regarding loss weighting, the relative contribution of the task-specific losses is also investigated during the development of the MMoTE model. Experiments showed that the optimal weighting depended on the dataset: for Company1, the best configuration used weights of 1 for the SLA loss and 3.5 for the resolution-time losses, whereas equal weights of 1 were optimal for Company2.

Regarding architectural hyperparameter tuning, the parameters explored included the projection dimension (256, 512, 768), the number of attention heads (4, 8, 16), the expansion dimension (512, 768, 1024), the feature dimension (64, 128, 256), and the hidden classification dimension (32, 64, 128). This exploration covered 35 configurations and 243 experiments. The best configuration on Company1, according to the Weighted F1 score, uses a projection dimension of 512, eight attention heads, an expansion dimension of 512, a feature dimension of 128, and a hidden classification dimension of 32.

\subsection{Resolution-time classification and Multi-Task learning}

As mentioned earlier, the distribution of resolution times is highly skewed, which makes it difficult to predict their exact values. We therefore also investigated its formulation as a classification problem. Starting from the five intervals initially defined with experts (0--2 h, 2--4 h, 4--8 h, 8--24 h, and 24 h+), the 24-hour threshold was retained because of its operational importance, while intermediate thresholds of 2.5, 5, and 8 hours were tested. The 8-hour threshold was selected as it yielded the best Weighted F1 results on both datasets and aligned with expert recommendations. The resulting three operational intervals were then compared with the original five intervals and a quantile-based strategy, as shown in Table~\ref{tab:binning_comparison}.

\begin{table}[htbp]
    \centering
    \caption{Comparison of Weighted F1-Scores Across Binning Strategies}
    \label{tab:binning_comparison}
    \resizebox{\textwidth}{!}{%
    \begin{tabular}{lcc}
        \toprule
        \textbf{Binning Strategy} &
        \textbf{Company1 (F1 Weighted)} &
        \textbf{Company2 (F1 Weighted)} \\
        \midrule
        Original Five Bins & 0.69 & 0.68 \\
        Quantile Binning & 0.50 & 0.50 \\
        Three Operational Bins (0--8, 8--24, 24+) & 0.73 & 0.71 \\
        \bottomrule
    \end{tabular}%
    }
\end{table}

The three operational intervals achieve the best Weighted F1 scores on both datasets, outperforming both the original five intervals and quantile binning. These results show that the choice of intervals is critical and that operational discretization provides a more robust and interpretable prediction. Rather than just replacing continuous regression, the classification task offers a complementary prediction that is directly relevant to ITSM operational needs.

We then used the MMoTE architecture to examine whether sharing experts across prediction tasks can improve performance. Three tasks are considered: SLA Violated, Resolution Time, and Resolution Time Binned. Each task is successively treated as the main task, while the other two are used as auxiliary tasks to analyze the impact of their combinations on prediction performance.

The results show that adding an auxiliary task can improve the performance of the main task, although the benefits depend on the task combination and the dataset. For resolution time prediction, the MAPE decreases from 0.29 to 0.19 for Company1 when Resolution Time Binned is added, and from 0.17 to 0.08 for Company2 when SLA Violated is used as the auxiliary task. Improvements in SLA prediction are more modest. Overall, these results show that the benefits of multi-task learning depend more on task complementarity than on the number of tasks learned simultaneously.

\subsection{Final comparison of Multi-Task architectures}

Table~\ref{tab:final_architecture_comparison} compares the adapted MMoTE architecture, which uses a TF-IDF-based text representation, with the proposed architecture incorporating Dual Embeddings from frozen BERT and Ollama models. Both approaches are evaluated under the same experimental conditions and on the three prediction tasks.

\begin{table}[htbp]
    \centering
    \caption{Comparison of MMoTE and the proposed architecture in the multitask setting.}
    \label{tab:final_architecture_comparison}
    \resizebox{\textwidth}{!}{%
    \begin{tabular}{llccc}
        \toprule
        \textbf{Model} & \textbf{Dataset} &
        \textbf{SLA F1 Weighted} &
        \textbf{Resolution Time MAPE} &
        \textbf{Resolution Time Binned F1 Weighted} \\
        \midrule
        MMoTE & Company1 & $0.76 \pm 0.01$ & $1.24 \pm 1.08$ & $0.71 \pm 0.00$ \\
        MMoTE & Company2 & $0.78 \pm 0.02$ & $0.14 \pm 0.03$ & $0.69 \pm 0.01$ \\
        \midrule
        Proposed Architecture & Company1 &
        $\mathbf{0.77 \pm 0.01}$ &
        $\mathbf{0.71 \pm 0.73}$ &
        $\mathbf{0.73 \pm 0.00}$ \\
        Proposed Architecture & Company2 &
        $0.78 \pm 0.02$ &
        $\mathbf{0.13 \pm 0.06}$ &
        $\mathbf{0.70 \pm 0.00}$ \\
        \bottomrule
    \end{tabular}%
    }
\end{table}

The results show that the improvements achieved by the proposed architecture vary depending on the tasks and datasets. For SLA prediction, performance improves slightly on Company1, from 0.76 to 0.77, while it remains stable on Company2 (0.78). The most significant improvement concerns resolution time regression on Company1, where the MAPE decreases from 1.24 to 0.71. For Company2, the MAPE decreases slightly from 0.14 to 0.13. Improvements are also observed in resolution time classification, where the Weighted F1 score increases from 0.71 to 0.73 for Company1 and from 0.69 to 0.70 for Company2.

These results suggest that the proposed architecture provides consistent improvements for resolution time prediction, particularly on Company1. While the improvement in SLA prediction is limited in the final comparison, the results for resolution time classification also show that the three operational intervals benefit from the richer textual representations.

Finally, two additional variants were tested to evaluate the value of more extensive architectural modifications. The first involves unfreezing the last two layers of BERT while keeping Ollama frozen. This configuration achieves a Weighted F1 score of 0.61 for SLA prediction and a MAPE of 0.28 for resolution time. Although it improves the regression score in this setting, it does not provide a consistent improvement across tasks and significantly increases computational cost. The second variant we tested, involves gradually freezing the SLA prediction branch when its validation Weighted F1 score reaches a predefined threshold. Experiments conducted with different thresholds show very limited gains, with no improvement significant enough to justify this additional complexity. These observations support retaining the proposed architecture in its initial configuration, with both language models frozen.

\section{Discussion and conclusion}

The results show that multi-task learning provides a suitable framework for combining heterogeneous information from ITSM tickets, including textual, categorical, and numerical features. The proposed architecture combines semantic representations from BERT and Ollama with structured ticket information, allowing different prediction tasks to benefit from shared representations. However, the benefits of multi-task learning depend on the complementarity of the tasks rather than simply on their number. The experiments also show that the balance between task-specific losses depends on the dataset, highlighting the importance of appropriate loss weighting.

Regarding resolution time prediction, the results show that classification into three operational intervals ($[0,8)$, $[8,24)$, and $[24,+\infty)$ provides better Weighted F1 scores than the original five intervals or quantile-based binning, reaching 0.73 on Company 1 and 0.71 on Company 2. This formulation offers more stable and interpretable predictions while preserving the important operational threshold of 24 hours. It does not replace continuous regression but provides a complementary prediction that can better support ITSM operational needs. Overall, the findings suggest that adapting prediction tasks to operational requirements can be as important as the choice of model architecture.

Despite these results, accurately predicting continuous resolution time remains challenging due to its highly skewed distribution and the presence of tickets with very long resolution times. The results also show a dependence on the dataset, particularly regarding the benefits of task combinations and the optimal loss weights. Further evaluation on additional datasets is therefore needed to assess the generalizability of the proposed approach and the selected time intervals.

Another limitation concerns the computational cost of using large language models. Although freezing BERT and Ollama reduces training costs, partial fine-tuning increases computational requirements without providing consistent improvements in our experiments. Future work could investigate dynamic task-weighting strategies, alternative discretization approaches, and more efficient fine-tuning methods. Finally, evaluation using temporal data splits and stricter control of feature availability would provide a better assessment of the model's performance in real deployment settings.

\bibliographystyle{unsrt}
\bibliography{bibfile}

\end{document}